\documentclass[runningheads]{llncs}
\usepackage[T1]{fontenc}
\usepackage{graphicx}
\usepackage{booktabs}
\usepackage{hyperref}
\usepackage{longtable}
\usepackage{multicol}
\usepackage{multirow}
\usepackage{placeins}
\usepackage{color}

\begin{document}
%
\title{Beyond Averaging Metrics: Patient-specific and Spatially Localised Evaluation of Synthetic MRI for Suspected Cauda Equina Syndrome}

\titlerunning{Beyond Averaging Metrics}

%
\author{Paul Banahan \inst{1,2,3} \and
        Prateek Mathur \inst{1,2} \and
        Molly Godson Treacy \inst{3} \and
        Edward McDermott \inst{3}\and
        David Caldwell \inst{3} \and
        Eimear Kyle \inst{3} \and
        Aonghus Lawlor \inst{1,2} \and
        Peter MacMahon \inst{3}  
} 
\authorrunning{Banahan et al.}
\institute{School of Computer Science, University College Dublin \and
           Rinn Artificial Intelligence: Research \& Innovation in Data Science and AI \and
           Mater Misericordiae University Hospital 
           }
\maketitle              
\begin{abstract}
Synthetic MRI generated from CT has potential value in emergency spine imaging, where MRI access may be delayed or constrained. However, evaluation of CT-to-MRI translation commonly relies on cohort-level quantitative metrics and aggregate reader scores, which may obscure clinically important failures in individual patients or local anatomical regions. This is especially problematic in suspected Cauda Equina Syndrome, where reliability depends on faithful depiction of the vertebral canal and pathology-relevant structures rather than average image similarity alone. In this pilot study, we examine whether apparent synthetic MRI performance persists beyond global averages. We re-analyse a blinded radiologist reader study using patient-wise rankings and signed confidence scores for canal and pathology assessment, and complement this with patient-wise quantitative metrics and patch-wise spatial analysis. Our results show that model rankings vary across patients, metrics, and clinical assessment criteria. Reader confidence also reveals case-specific disagreement, while patch-wise metric maps demonstrate spatially heterogeneous fidelity within individual images. These findings show that aggregate evaluation can mask patient-specific and region-specific failure modes. We argue that stronger clinical translation of synthetic MRI requires evaluation frameworks that are patient-aware, region-aware, and metric-aware, with patch-wise analysis providing one practical route to greater transparency.

\keywords{Generative AI \and Clinical Evaluation \and Image-to-Image Translation \and Spine Imaging}
\end{abstract}
\section{Introduction}

Generative AI has shown considerable promise for medical image synthesis and image-to-image translation, with applications spanning modality translation, synthesis, and data augmentation \cite{kazerouni2022diffusion-9cd,mathur2025simulation-8b7}. In principle, such methods could help synthesise imaging contrasts or modalities that are difficult to obtain because of limited resources, access constraints, or patient-specific contraindications. This is particularly relevant in emergency imaging, where clinical decisions are time-sensitive and diagnostic information may be constrained. Cauda Equina Syndrome (CES) is one such emergency presentation, in which lumbar disc herniation or other compressive pathology may cause acute neural compression requiring urgent assessment \cite{dempsey2024optimized-d6a,mcnamee2013imaging}. Although MRI remains the reference modality for evaluating suspected CES, it may be unavailable or delayed because of limited scanner access, patient transfer, implanted devices, metallic foreign bodies, severe pain, claustrophobia, or the need for additional MR safety assessment \cite{esr2024european-8f7}. CT is widely available and rapid in acute settings, but provides limited soft-tissue contrast for evaluating spinal pathology \cite{ginde2008availability}. This gap between imaging availability and diagnostic standards has motivated interest in cross-modal CT-to-MRI translation, where generative models synthesise a target modality from an available source modality~\cite{li2024brain-849,mathur2025simulation-8b7}.

Despite the promise of generative AI, evaluation of medical image-to-image translation models often remains centred on aggregate performance under controlled benchmark conditions. A substantial body of work has explored synthetic CT, MRI, PET, and cross-modality translation, commonly reporting strong average performance using full-reference quantitative metrics such as peak signal to noise ratio (PSNR), structural similarity index (SSIM), mean absolute error (MAE), mean squared error (MSE), and perceptual similarity measures \cite{dayarathna2024deep-df3,mcnaughton2023machine-a23}. These summaries are useful for comparing methods and demonstrating technical feasibility, but they are typically computed across curated test cohorts, slices, or volumes, and have been shown to be sensitive to minor distortions in image quality \cite{dohmen2025similarity-1f4}. While the metrics describe what works well on average, it is not guaranteed that a model may be reliable for a specific patient in a specific clinical encounter. This distinction is critical in emergency imaging, where the question is not whether a synthetic image resembles the target distribution in aggregate, but whether it provides trustworthy information for the patient currently being assessed. As argued more broadly for clinical prediction models, technical performance alone does not make a model clinically useful; its value depends on whether it can support meaningful decisions for patients in practice \cite{markowetz2024all-e44}. 

Recently, the importance of clinician evaluation has led to several studies including reader studies assessing the synthetic images \cite{lorsakul2023simulation-273,mathur2025simulation-8b7,seyfarth2025simulation-566}. However, clinical evaluation is often limited to Turing-style assessment or comparative reader ranking, with aggregate reader scores used to establish methodological superiority. Such studies rarely examine case-level failure modes or whether model performance remains stable across individual patients and clinically relevant anatomical regions. In medical imaging AI, this concern is closely related to hidden stratification, where apparently strong aggregate performance may conceal clinically meaningful failures in specific cases or subgroups \cite{ghassemi2020hidden-169}. For suspected CES, this issue is especially relevant because not all regions of an image carry the same clinical significance: degradation near the vertebral canal or compressive pathology is not equivalent to mismatch in peripheral anatomy or background tissue. A recent blinded reader study in this setting evaluated five CT-to-MRI generative models using aggregate quantitative metrics and expert ratings \cite{survey_paper_isbi}, but did not examine whether model performance was stable across individual patients or whether quantitative scores changed when assessed locally rather than over the whole image. The unresolved question is therefore whether apparent synthetic MRI quality persists at the level of the individual patient and the clinically relevant image region, rather than only in cohort-level or whole-slice averages.

In this pilot study, we examine whether apparent synthetic MRI quality remains stable when evaluated beyond cohort-level and whole-image averages. The aim is not to claim deployment readiness or identify a universally superior model, but to characterise how aggregate evaluation can obscure patient-specific and spatially localised failure modes. We therefore combine an in-depth patient-wise analysis of a double-blind, randomised clinician survey with a complementary quantitative assessment using standard full-reference image fidelity metrics. The clinical analysis examines variation in reader rankings, anatomical plausibility, pathology assessment, and diagnostic confidence across individual patients and models. The quantitative analysis examines how conventional metrics vary across patients and metric families, and extends this by introducing a patch-wise breakdown that maps local metric behaviour across the image. This region-aware analysis allows us to distinguish globally plausible synthetic MRIs from images that may contain localised degradation near clinically relevant anatomy. Together, these analyses show that evaluation of CT-to-MRI translation for suspected CES should move beyond average performance and explicitly consider patient-level reliability, spatially localised fidelity, and the choice of metric used to support claims of image quality. 

\section{Methods}
\subsection{Dataset} 
The dataset consists of 66 patients with paired lumbar spine CT and T2-weighted MRI scans acquired within 24 hours of each other for patients presenting to the emergency department with suspected CES as part of a pilot study optimising the CT imaging protocol for emergent spinal conditions~\cite{Dempsey2024}. The CT imaging protocol is optimised for CES detection and soft tissue conspicuity.
All image pairs have been co-registered by expert radiologists, with annotations available for multiple anatomical structures (e.g., vertebrae, aorta, and organs).
The dataset was split into 70:20:10 patients for training, validation, and testing and 2D sagittal slices were extracted from the original 3D images. The scans in the dataset have non-isotropic resolution (i.e. different slice dimensions and pixel spacing) that varies between patients. To avoid distorting critical anatomical features and introducing interpolation artifacts a 2D slice-by-slice approach offering greater robustness and generalisability to this data heterogeneity at the cost of inter-slice consistency. All images were min-max normalised before being fed into the models, and were cropped between the L1 vertebrae and the sacrum anatomical landmarks. The images were resized to $256\times256$ pixels to ensure uniform input dimensions. Soft-tissue weight maps were generated by applying a soft-tissue CT window (level 125, width 150), followed by intensity normalisation, high-intensity thresholding to suppress osseous structures, and re-normalisation of the residual image to emphasise soft-tissue regions.

\subsection{Model selection}
\begin{figure}[t!] 
    \centering
    \includegraphics[width=\linewidth]{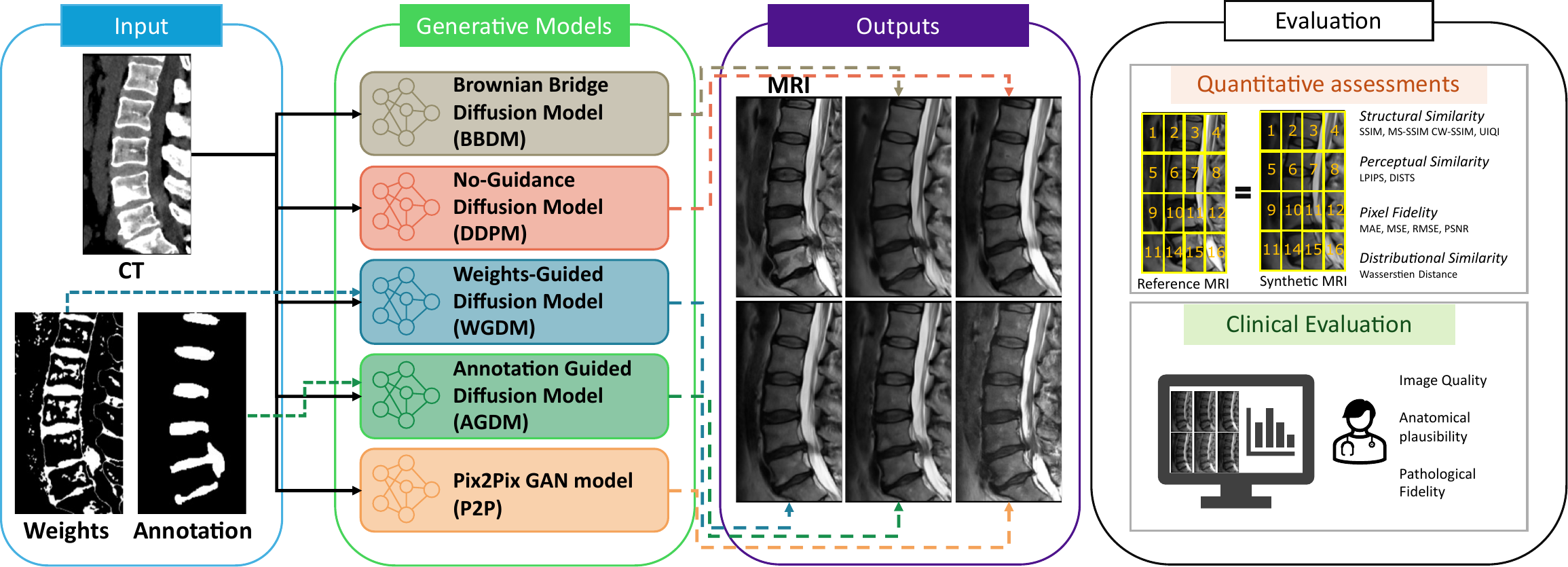}
    \caption{Overview of the proposed CT-to-MRI evaluation framework. The framework summarises the input data, evaluated generative models, and complementary assessment criteria, including blinded clinical evaluation, whole-image quantitative metrics, patient-wise analysis, and patch-wise spatial assessment of localised synthetic MRI reliability.}
    \label{fig:experiment_design}
\end{figure}

\autoref{fig:experiment_design} presents a schematic view of the design of this study. We selected five representative paradigms for paired 2D CT-to-MRI translation, spanning adversarial and diffusion-based approaches and differing primarily in their degree of conditioning and generative stochasticity. 
The Pix2Pix \cite{Isola_2017_CVPR} model serves as a deterministic adversarial benchmark for cross-modal image translation. Although an older generation architecture, evidence from clinician-based evaluations indicates that Pix2Pix-generated images can receive high quality ratings from observers \cite{mathur2025simulation-8b7}. Diffusion-based models were selected due to their increasing prominence in medical image synthesis \cite{kazerouni2022diffusion-9cd}. 
A standard denoising diffusion probabilistic model (DDPM) \cite{ho2020denoising-6cc} was selected as a diffusion baseline. To further assess the influence of additional structural guidance on translation reliability, we implemented an annotation-guided diffusion model (AGDM), conditioning synthesis on expert-defined anatomical masks, and a weights-guided diffusion model (WGDM), incorporating soft-tissue priors directly extracted from the input CT.
Finally, a Brownian Bridge Diffusion model (BBDM) \cite{li2023bbdm-78e}  was included to represent bridge-based formulation of conditional diffusion, in which generation is modelled as a stochastic interpolation between source and target modalities. Intuitively, such approaches aim to better preserve cross-domain correspondences and mitigate generative drift.  All models were trained on a single NVIDIA 4090 GPU, for 500 epochs with a batch size of 4.

\subsection{Clinical Evaluation}

\begin{figure}[b!]
    \centering
    \includegraphics[width=\linewidth]{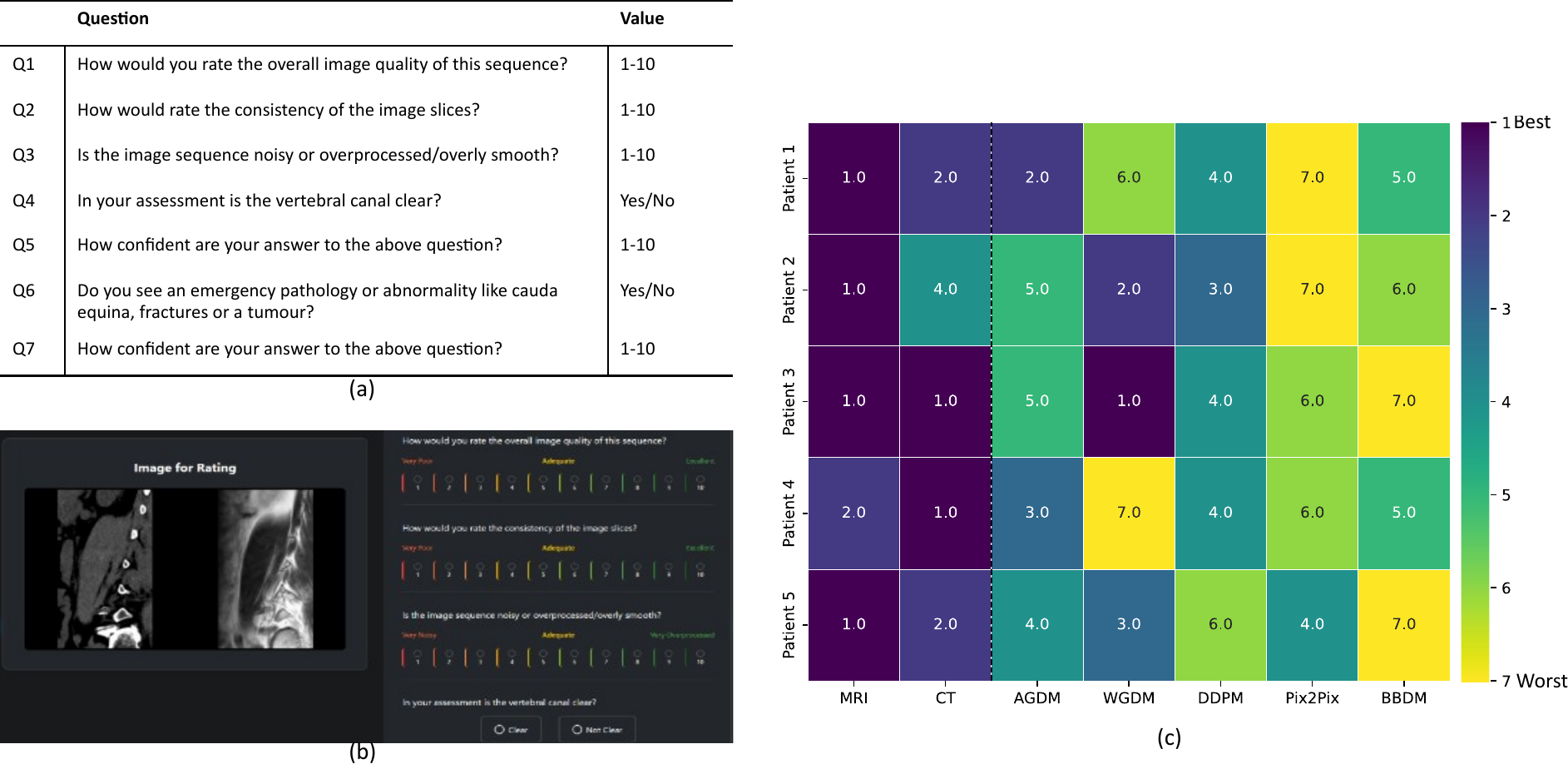}
    \caption{Clinical survey design and patient-wise ranking results.
(a) Survey questions developed in collaboration with clinical experts to assess perceived image quality, anatomical plausibility, and diagnostic confidence. (b) Preview of the double-blind, randomised survey delivery application, in which observers reviewed real CT alongside either real or synthetic MRI-like images. (c) Mean patient-wise rankings for each modality/method, where rank 1 indicates the best-rated model and rank 7 the worst-rated model; ties were permitted. }
    \label{fig:clinical_survey}
\end{figure}

The synthetic images generated by the selected trained models were presented to expert radiologists in a double-blind, randomised survey delivered through a custom-designed web application. \autoref{fig:clinical_survey}(a,b) shows the survey questions and an example view of the application as presented to the radiologists. The survey questions were developed in collaboration with clinical experts, with wording designed to promote consistent interpretation while allowing room for individual clinical judgement. Questions 1--3 assessed perceived image quality, inter-slice consistency, and image texture. Higher scores were desirable for overall quality and inter-slice consistency, whereas intermediate scores were preferred for texture, indicating realistic appearance without the image being perceived as either excessively noisy or overly smooth. This bipolar texture scale was chosen based on clinician feedback, reflecting the familiar radiological judgement that diagnostically acceptable images should be neither excessively noisy nor artificially smooth. Questions 4 and 6 assessed anatomical plausibility and pathological representativeness, respectively, while Questions 5 and 7 recorded the experts' confidence in these assessments. Following established survey-design principles, the interface was designed to reduce respondent burden through single-click Likert-scale responses, a consistent visual layout, minimal navigation steps, and colour-coded response cues to support rapid interpretation ratings \cite{ware2019information}.


\section{Quantitative metrics}
Following established practice, we quantitatively assessed the synthesised MR images using a complementary suite of full-reference metrics spanning pixel-level fidelity, structural similarity, perceptual feature similarity, and distributional similarity\cite{dohmen2025similarity-1f4,dohmen2024deep-639}. Pixel-level fidelity metrics included mean absolute error (MAE), mean squared error (MSE), root mean squared error (RMSE), and peak signal-to-noise ratio (PSNR). These metrics quantify pixel-wise intensity agreement between the synthetic and reference MR images, and therefore provide a direct measure of reconstruction error. Structural similarity was assessed using structural similarity index (SSIM), multi-scale SSIM (MS-SSIM), universal image quality index (UIQI), and Complex Wavelet-SSIM (CW-SSIM) \cite{sampat2009complex-1f8}, which compare image structure, contrast, and local spatial consistency rather than absolute intensity alone. Perceptual feature similarity was measured using LPIPS and DISTS, which assess differences in learned or perceptually motivated feature representations. Finally, Wasserstein Distance was used to quantify distributional discrepancy between the synthetic and reference images. Together, these metrics provide complementary views of synthetic image fidelity; however, because each metric emphasises different image properties and are sensitive to distortions, they should not be interpreted as interchangeable measures of clinical reliability \cite{dohmen2025similarity-1f4}.

\section{Spatially localised evaluation}
There is growing evidence that commonly used quantitative metrics do not necessarily align with clinical opinion and may be sensitive to minor distortions in image quality \cite{survey_paper_isbi,dohmen2025similarity-1f4,mathur2025simulation-8b7}. A further limitation is that these metrics are typically computed over the entire image, whereas the clinical objective may depend on a small and anatomically specific region. In suspected CES, for example, the key abnormality relates to narrowing or compression of the spinal canal, often caused by intervertebral disc herniation, while large portions of the surrounding vertebral and soft-tissue anatomy may remain less clinically relevant. Global quantitative metrics may therefore be dominated by broad regions of preserved anatomy and fail to reflect local degradation near the canal or pathology. To examine this limitation, we performed a patch-wise quantitative evaluation to assess whether standard metrics provide reliable local information in the absence of expert review. The synthesised and reference MR images were divided into regular $4 \times 4$ grids, and selected metrics, including CW-SSIM, PSNR, MAE, MSE, and Wasserstein Distance (WD), were computed independently within each patch. This patch-wise analysis was designed to characterise spatial variation in metric behaviour, identify local regions of reduced score, and assess whether favourable whole-image scores are preserved across clinically relevant image regions. Rather than treating patch-wise metrics as a replacement for expert evaluation, we use them as a complementary tool to expose spatially localised failures that may be obscured by global averages.

\section{Results and Discussions}
\subsection{Quantitative Metrics analysis}

\begin{table}[t!]
\centering
\caption{Global quantitative metrics across patients. Best-performing values are shown in bold.}
\label{tab:global_metrics}
\resizebox{\linewidth}{!}{
\begin{tabular}{lrrrrr}
\toprule
Metric & AGDM & BBDM & DDPM & Pix2Pix & WGDM \\
\midrule

\multicolumn{6}{l}{\textit{Pixel fidelity and intensity matching}} \\
MSE ($\downarrow$) & 97.388 $\pm$ 5.350 & \textbf{93.619 $\pm$ 6.896} & 97.194 $\pm$ 6.265 & 100.775 $\pm$ 3.825 & 97.059 $\pm$ 5.958 \\
MAE ($\downarrow$)  & 112.074 $\pm$ 27.431 & 139.230 $\pm$ 24.246 & 112.047 $\pm$ 27.907 & \textbf{99.794 $\pm$ 21.291} & 114.537 $\pm$ 26.327 \\
PSNR ($\uparrow$)  & 28.252 $\pm$ 0.242 & \textbf{28.429 $\pm$ 0.327} & 28.264 $\pm$ 0.291 & 28.100 $\pm$ 0.164 & 28.269 $\pm$ 0.274 \\

\addlinespace
\multicolumn{6}{l}{\textit{Structural similarity}} \\
SSIM ($\uparrow$) & 0.455 $\pm$ 0.101 & \textbf{0.462 $\pm$ 0.099} & 0.460 $\pm$ 0.097 & 0.405 $\pm$ 0.087 & 0.450 $\pm$ 0.099 \\
MS-SSIM ($\uparrow$) & 0.676 $\pm$ 0.168 & 0.669 $\pm$ 0.125 & \textbf{0.680 $\pm$ 0.130} & 0.654 $\pm$ 0.122 & 0.677 $\pm$ 0.136 \\
UIQI ($\uparrow$) & \textbf{0.193 $\pm$ 0.079} & 0.188 $\pm$ 0.075 & 0.191 $\pm$ 0.075 & 0.146 $\pm$ 0.062 & 0.182 $\pm$ 0.075 \\
CW-SSIM ($\uparrow$) & \textbf{0.814 $\pm$ 0.271} & 0.804 $\pm$ 0.262 & 0.812 $\pm$ 0.271 & 0.788 $\pm$ 0.215 & 0.813 $\pm$ 0.272 \\

\addlinespace
\multicolumn{6}{l}{\textit{Perceptual feature similarity}} \\
LPIPS ($\downarrow$)  & 0.382 $\pm$ 0.100 & 0.410 $\pm$ 0.087 & 0.387 $\pm$ 0.094 & \textbf{0.380 $\pm$ 0.078} & 0.383 $\pm$ 0.093 \\
DISTS ($\downarrow$)  & 0.235 $\pm$ 0.042 & 0.262 $\pm$ 0.038 & 0.236 $\pm$ 0.044 & \textbf{0.228 $\pm$ 0.042} & 0.234 $\pm$ 0.044 \\

\addlinespace
\multicolumn{6}{l}{\textit{Distributional similarity}} \\
WD ($\downarrow$)  & 16.554 $\pm$ 10.856 & \textbf{14.654 $\pm$ 10.006} & 17.226 $\pm$ 12.845 & 19.083 $\pm$ 10.607 & 15.152 $\pm$ 11.255 \\
FID ($\downarrow$) & 1.184 $\pm$ 0.142 & \textbf{1.171 $\pm$ 0.162} & 1.188 $\pm$ 0.138 & 1.221 $\pm$ 0.267 & 1.184 $\pm$ 0.146  \\
KID ($\downarrow$) & \textbf{0.068 $\pm$ 0.038} & 0.121 $\pm$ 0.055 & 0.072 $\pm$ 0.049 & 0.077 $\pm$ 0.021 & 0.081 $\pm$ 0.047 \\

\bottomrule
\end{tabular}}
\end{table}

\autoref{tab:global_metrics} reports the average global quantitative metrics across all patients in the test cohort. BBDM achieved the most favourable average performance across 5 of the 12 metrics, followed by Pix2Pix, which achieved the most favourable score in 3 metrics. However, the leading model varied across metric families, indicating that global averages provide a useful summary of overall image fidelity but do not yield a stable model ranking across all evaluation criteria.

\begin{figure}[!b]
    \centering
    \includegraphics[width=\linewidth]{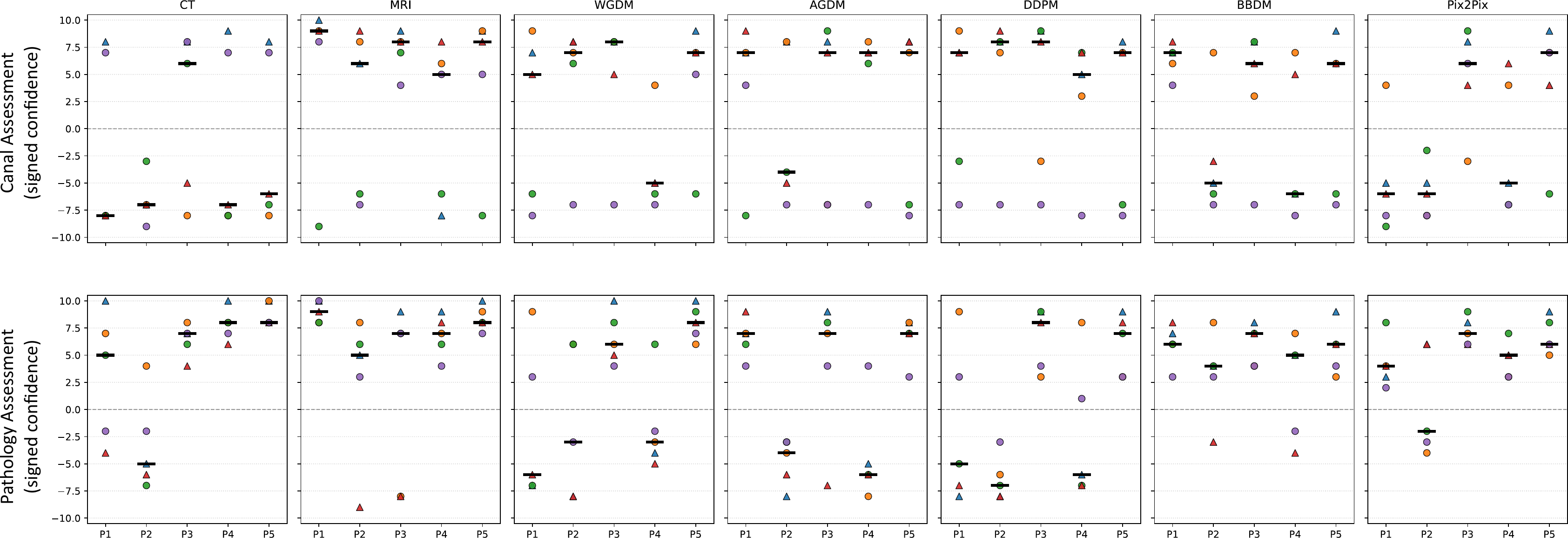}
    \caption{Patient-wise signed confidence scores for canal and pathology assessment. Signed confidence scores are shown for each image synthetic set evaluated across five patients and five radiologist readers. Positive values indicate confident favourable assessments, while negative values indicate confident unfavourable or incorrect assessments. The top row shows vertebral canal assessment and the bottom row shows pathology assessment. Marker colour denotes individual readers, with triangles indicating consultant radiologists and circles indicating registrar radiologists; black horizontal bars show the central tendency across readers for each patient. The figure demonstrates substantial patient- and reader-level heterogeneity, with no synthetic method producing uniformly favourable confidence across all cases.}
    \label{fig:canal_pathology_assessment}
\end{figure}
\autoref{tab:patient_selected_metrics} provides a closer look at patient-wise slice-averaged performance for selected complementary metrics. No model was consistently favoured across all patients and metrics, with performance varying by both case and evaluation criterion. BBDM achieved favourable PSNR, MSE, and WD values for several patients, particularly Patients 1, 3, and 5, while AGDM was favoured across multiple metrics for Patient 2. Pix2Pix achieved the lowest MAE for all five patients, but this did not consistently translate to favourable PSNR, MSE, or CW-SSIM, indicating that lower absolute intensity error does not necessarily correspond to stronger structural agreement. A notable case-specific pattern was observed for Patient 4, where Pix2Pix achieved the most favourable score in 3 of the 5 selected metrics, including CW-SSIM, MAE, and WD. Visual inspection of the corresponding reference MRI (\autoref{fig:model-patient-wise-patch-metrics}) suggests that this case differs from the rest of the cohort in contrast and texture, with similar textural characteristics also visible in the Pix2Pix outputs. This highlights the sensitivity of quantitative metrics to patient-specific image appearance, local texture, contrast, and distortion characteristics, rather than indicating uniformly superior clinical fidelity.

For each quantitative metric, we used the Friedman test to assess whether model rankings differed across the five patients. Where the Friedman test suggested evidence of overall rank differences, post-hoc paired Wilcoxon signed-rank tests with Holm correction were performed; however, no pairwise model comparison remained statistically significant after correction. Given the small test cohort ($n=5$ patients), these tests were treated as exploratory evidence of ranking variability rather than definitive model superiority.

\begin{table}[t!]
\centering
\caption{Patient-wise slice-averaged performance for selected complementary metrics. Values are reported as mean $\pm$ standard deviation across slices. Best-performing model per patient and metric is shown in bold. Arrows indicate whether higher ($\uparrow$) or lower ($\downarrow$) values are favourable.}
\label{tab:patient_selected_metrics}
\resizebox{\linewidth}{!}{
\begin{tabular}{llrrrrr}
\toprule
Patient & Metric & AGDM & BBDM & DDPM & Pix2Pix & WGDM \\
\midrule

\multirow{5}{*}{Patient 1}
& CW-SSIM $\uparrow$ & \textbf{0.958 $\pm$ 0.067} & \textbf{0.958 $\pm$ 0.067} & 0.956 $\pm$ 0.066 & 0.907 $\pm$ 0.082 & \textbf{0.958 $\pm$ 0.067} \\
& PSNR $\uparrow$ & 28.330 ± 0.415 & \textbf{28.612 ± 0.206} & 28.321 ± 0.333 & 28.150 ± 0.153 & 28.395 ± 0.356 \\
& MAE $\downarrow$   & 98.145 $\pm$ 29.822 & 135.091 $\pm$ 21.325 & 93.423 $\pm$ 17.632 & \textbf{89.095 $\pm$ 11.600} & 100.801 $\pm$ 25.183 \\
& MSE & 95.943 ± 9.097 & \textbf{89.607 ± 4.330} & 95.983 ± 7.288 & 99.628 ± 3.501 & 94.396 ± 7.629 \\
& WD $\downarrow$    & 20.332 $\pm$ 16.249 & \textbf{9.192 $\pm$ 5.682} & 18.762 $\pm$ 13.854 & 19.001 $\pm$ 10.534 & 15.499 $\pm$ 11.275 \\
\midrule

\multirow{5}{*}{Patient 2}
& CW-SSIM $\uparrow$ & 0.906 $\pm$ 0.132 & \textbf{0.907 $\pm$ 0.136} & 0.905 $\pm$ 0.136 & 0.872 $\pm$ 0.112 & \textbf{0.907 $\pm$ 0.136} \\
& PSNR $\uparrow$ & \textbf{28.251 ± 0.168} & 28.171 ± 0.162 & 28.249 ± 0.175 & 28.158 ± 0.132 & 28.170 ± 0.173 \\
& MAE $\downarrow$   & 114.370 $\pm$ 21.112 & 159.750 $\pm$ 17.759 & 121.988 $\pm$ 21.732 & \textbf{109.656 $\pm$ 13.186} & 119.020 $\pm$ 23.191 \\
& MSE $\downarrow$ & \textbf{97.334 ± 3.790} & 99.156 ± 3.686 & 97.399 ± 3.973 & 99.416 ± 3.045 & 99.173 ± 4.016 \\
& WD $\downarrow$    & \textbf{16.414 $\pm$ 11.644} & 19.199 $\pm$ 7.827 & 18.087 $\pm$ 18.906 & 17.595 $\pm$ 13.417 & 18.287 $\pm$ 16.125 \\
\midrule

\multirow{5}{*}{Patient 3}
& CW-SSIM $\uparrow$ & \textbf{0.987 $\pm$ 0.027} & 0.947 $\pm$ 0.096 & 0.982 $\pm$ 0.034 & 0.821 $\pm$ 0.211 & 0.986 $\pm$ 0.028 \\
& PSNR $\uparrow$  & 28.241 ± 0.251 & \textbf{28.804 ± 0.392} & 28.329 ± 0.481 & 27.928 ± 0.170 & 28.315 ± 0.395 \\
& MAE $\downarrow$   & 88.446 $\pm$ 17.839 & 115.955 $\pm$ 25.025 & 83.212 $\pm$ 17.918 & \textbf{74.200 $\pm$ 8.811} & 89.567 $\pm$ 17.000 \\
& MSE $\downarrow$ & 97.647 ± 5.614 & \textbf{85.998 ± 8.248} & 96.093 ± 10.171 & 104.859 ± 4.047 & 96.223 ± 8.549 \\
& WD $\downarrow$    & 13.758 $\pm$ 8.899 & \textbf{9.424 $\pm$ 9.876} & 17.312 $\pm$ 11.001 & 28.045 $\pm$ 9.828 & 13.933 $\pm$ 9.805 \\
\midrule

\multirow{5}{*}{Patient 4}
& CW-SSIM $\uparrow$ & 0.331 $\pm$ 0.163 & 0.343 $\pm$ 0.154 & 0.330 $\pm$ 0.165 & \textbf{0.457 $\pm$ 0.107} & 0.330 $\pm$ 0.163 \\
 & PSNR $\uparrow$  & 28.151 ± 0.088 & \textbf{28.244 ± 0.122} & 28.138 ± 0.115 & 28.084 ± 0.093 & 28.189 ± 0.145 \\
& MAE $\downarrow$   & 137.495 $\pm$ 17.703 & 151.285 $\pm$ 13.340 & 140.833 $\pm$ 16.009 & \textbf{125.054 $\pm$ 15.577} & 136.551 $\pm$ 16.345 \\
& MSE & 99.561 ± 2.011 & \textbf{}{97.476 ± 2.718} & 99.875 ± 2.670 & 101.098 ± 2.174 & 98.720 ± 3.306 \\
& WD $\downarrow$    & 20.734 $\pm$ 5.162 & 25.955 $\pm$ 6.360 & 20.943 $\pm$ 5.938 & \textbf{18.336 $\pm$ 4.623} & 18.354 $\pm$ 6.730 \\
\midrule

\multirow{5}{*}{Patient 5}
& CW-SSIM $\uparrow$ & 0.896 $\pm$ 0.128 & 0.871 $\pm$ 0.118 & \textbf{0.897 $\pm$ 0.129} & 0.891 $\pm$ 0.118 & 0.896 $\pm$ 0.128 \\
& PSNR $\uparrow$  & 28.297 ± 0.144 & \textbf{28.363 ± 0.144} & 28.291 ± 0.168 & 28.179 ± 0.129 & 28.297 ± 0.146 \\
& MAE $\downarrow$ & 120.431 $\pm$ 20.224 & 130.605 $\pm$ 12.956 & 117.890 $\pm$ 20.605 & \textbf{98.405 $\pm$ 11.517} & 125.133 $\pm$ 19.034 \\
& MSE $\downarrow$ & 96.299 ± 3.212 & \textbf{94.851 ± 3.188} & 96.443 ± 3.779 & 98.935 ± 2.955 & 96.300 ± 3.240 \\
& WD $\downarrow$  & 11.506 $\pm$ 6.041 & \textbf{8.144 $\pm$ 4.786} & 10.722 $\pm$ 7.289 & 12.475 $\pm$ 5.240 & 9.046 $\pm$ 6.264 \\
\bottomrule
\end{tabular}}
\end{table}

\subsection{Reader-wise analysis}
The blinded, randomised reader study was conducted with five radiologists with varying levels of expertise, comprising two consultants and three registrar radiologists. For each patient, reader responses were converted into rankings from 1 to 7, where rank 1 indicated the most favourable assessment and rank 7 the least favourable assessment. The ranked set included the input CT, the reference MRI, and the five synthetic MRI outputs, with the reference MRI included in the randomised image set to preserve blinding. The patient-wise rankings in \autoref{fig:clinical_survey}(c) show that reader preference was not stable across patients or methods. The reference MRI was ranked most favourably for most cases reinforcing MRI as the clinical standard, but CT was also highly ranked for several patients, including being ranked first for Patients 3 and 4. Among the synthetic methods, no model achieved consistently favourable rankings across all patients: WGDM was ranked highly for Patients 2, 3, and 5, but poorly for Patients 1 and 4, while AGDM showed moderate performance with patient-specific variation. Pix2Pix and BBDM were generally ranked less favourably in this clinical assessment, despite favourable scores for some quantitative metrics. These results indicate that aggregate reader scores can obscure substantial patient-specific variation in perceived clinical utility.

\autoref{fig:canal_pathology_assessment} shows signed confidence scores for canal and pathology assessment across readers, patients, and image sources. Positive values indicate confident favourable assessments, whereas negative values indicate confident unfavourable or incorrect assessments. The results show substantial heterogeneity at both the patient and reader level. Even when a method achieves favourable average rankings, individual patients show marked variation, with some image sets producing confident positive assessments for one case and confident negative assessments for another. The marker shapes further indicate that variation was not confined to differences in experience. The consultant readers, shown as triangles, did not always converge with one another and in several cases differed from the registrar readers, shown as circles. Similarly, some registrar assessments aligned closely with consultant scores for particular patients and methods. This suggests that disagreement was not simply explained by seniority, but reflected case- and image-specific uncertainty in clinical interpretation. This pattern is visible for both canal assessment and pathology assessment, suggesting that clinical utility is not stable across cases. Reference MRI generally produced more favourable signed confidence scores, as expected, but the spread across readers shows that some cases remained clinically challenging even with the actual MRI. Among synthetic methods, no model produced uniformly positive signed confidence across all patients and readers. WGDM, AGDM, DDPM, BBDM, and Pix2Pix each show patient-specific drops, with several instances where readers assigned negative confidence despite positive scores for other patients. This reinforces the central finding that aggregate reader rankings can obscure clinically meaningful case-level failures. The figure therefore supports a patient-wise interpretation of synthetic MRI reliability, where the key question is not only whether a model performs well on average, but whether it consistently supports canal and pathology assessment for each individual patient.

\FloatBarrier

\begin{figure}[!b]
    \centering
    \includegraphics[width=\linewidth]{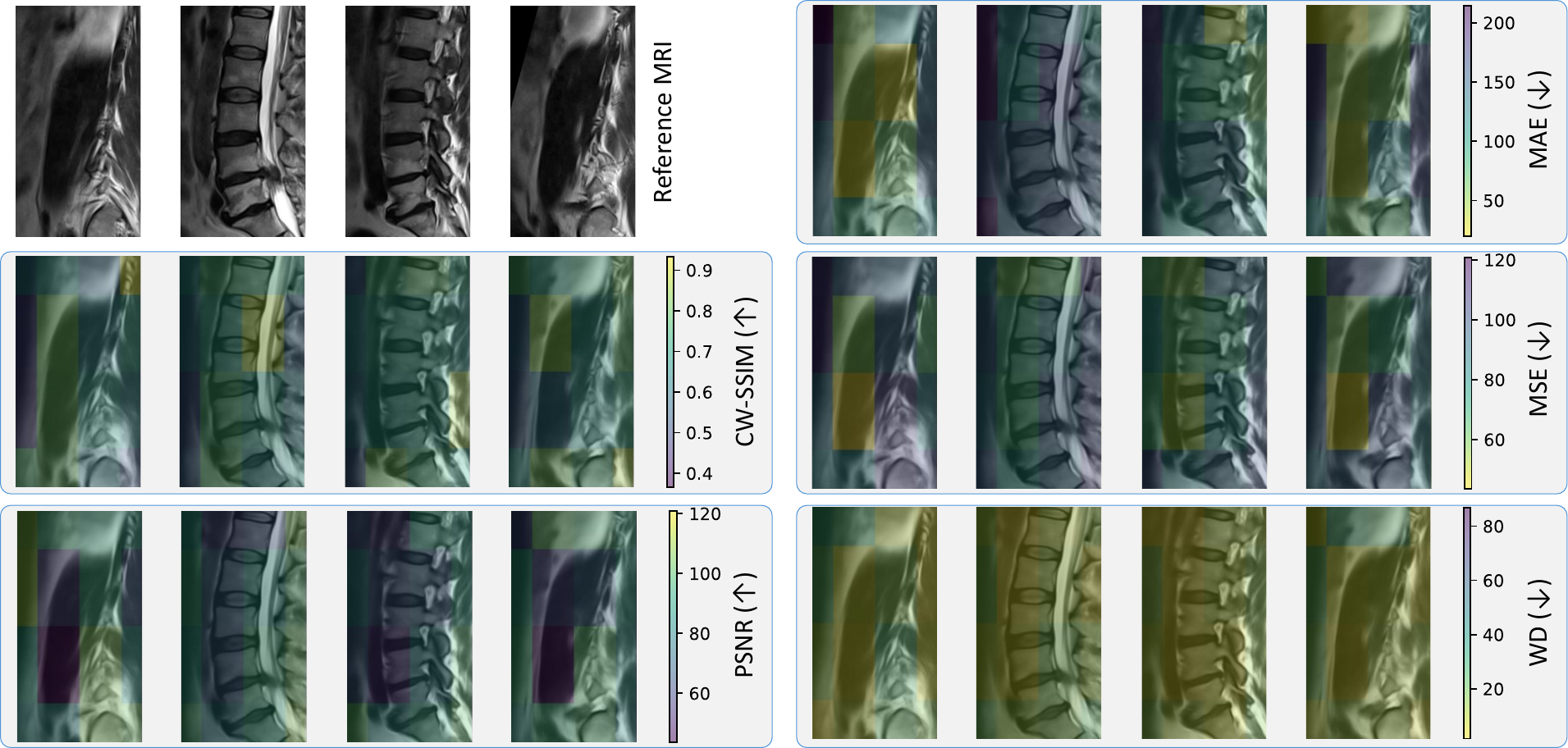}
    \caption{Patch-wise metric maps for a patient with CES and BBDM-generated MRI. Reference MRI slices are shown for anatomical context, followed by spatial overlays for CW-SSIM, PSNR, MAE, MSE, and Wasserstein distance (WD). The maps illustrate that quantitative similarity is spatially heterogeneous, with local metric behaviour varying across peripheral and midline sagittal regions. Arrows and brighter regions (yellow) denote the favourable direction for each metric.}
    \label{fig:bbdm_metrics_comp}
\end{figure}

\subsection{Patch-wise spatial analysis}
Given the large number of patient--model--metric combinations, patch-wise visualisation was performed for a representative high-performing model rather than for all models. BBDM was selected for this analysis because it achieved the most favourable average performance across the largest number of global quantitative metrics in \autoref{tab:global_metrics}. This selection allows us to examine whether a model that appears strong under aggregate quantitative assessment also preserves metric performance spatially across clinically relevant regions.
\autoref{fig:bbdm_metrics_comp} shows patch-wise metric maps for a representative patient with CES using BBDM-generated MRI. The reference MRI slices demonstrate the anatomical variation across sagittal positions, including peripheral slices with limited canal visibility and more central slices where the vertebral canal and lower lumbar disc levels are clearly visible. The overlaid patch-wise metrics show that quantitative agreement is spatially heterogeneous rather than uniformly distributed across the image. CW-SSIM and PSNR show relatively favourable values in some central regions, but also local reductions across selected patches, indicating that structural and signal fidelity fluctuate within the same generated regions. Error-based metrics, including MAE and MSE, highlight different regions of disagreement, while WD shows a broader distributional pattern that does not fully coincide with the other metrics.

This figure illustrates two important findings. First, whole-image averages can obscure local degradation, because favourable agreement in large regions of the image may coexist with poorer agreement in smaller anatomical regions. Second, different metrics emphasise different image properties: CW-SSIM is more sensitive to local structural consistency, PSNR/MAE/MSE reflect intensity-level agreement, and WD captures distributional mismatch. As a result, a region that appears favourable under one metric may not be equally favourable under another. This supports the use of patch-wise evaluation as a complementary analysis, but not as a replacement for expert review, to identify where quantitative agreement is preserved and where local failures may occur in clinically relevant anatomy.

\begin{figure}[!b]
    \centering
    \includegraphics[width=0.75\linewidth,keepaspectratio]{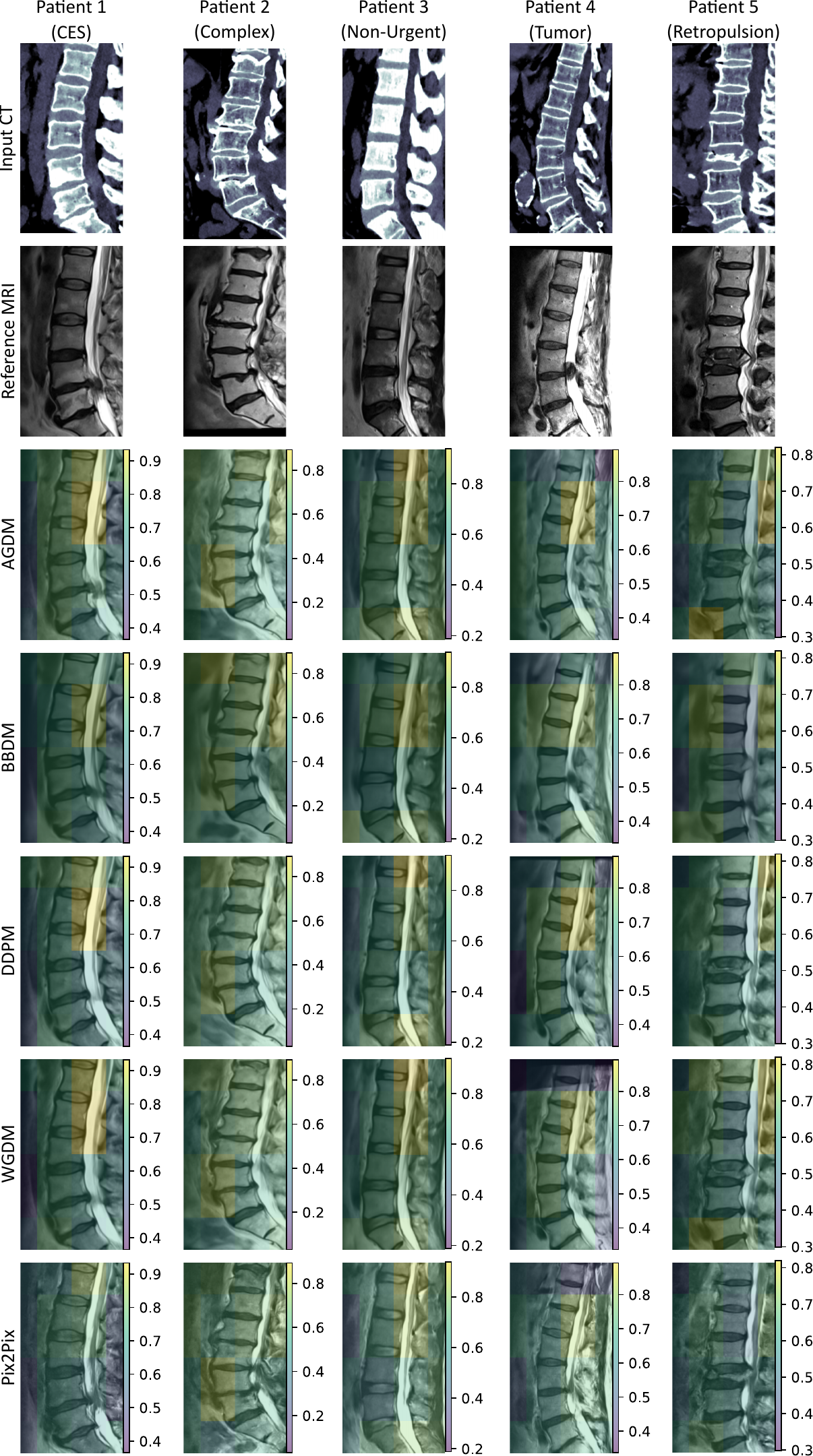}
    \caption{Patch-wise CW-SSIM analysis across patients and generative models. Input CT and reference MRI are shown above synthetic MRI outputs with patch-wise CW-SSIM overlaid. Patient presentations in order include CES, multi-disc degenerative disease, a non-urgent presentation, spinal canal tumour, and retropulsion fracture. The maps show spatially heterogeneous structural agreement across patients and models. Colour scales are normalised per patient, so comparisons should be made within each patient column.}
    \label{fig:model-patient-wise-patch-metrics}
\end{figure}

\autoref{fig:model-patient-wise-patch-metrics} shows patch-wise CW-SSIM overlays across all five evaluated models and all five test patients. The maps show that structural similarity is not spatially uniform within each synthetic MRI, and that the location of reduced agreement varies across both patients and models. In several cases, relatively favourable CW-SSIM values are observed in broad regions of the image, while lower-similarity patches appear in more localised anatomical regions, including midline and canal-adjacent areas. This demonstrates that whole-image CW-SSIM can mask spatially localised degradation. The figure also shows that model behaviour is patient-dependent. For example, some models maintain similar spatial patterns for one patient but show more pronounced local reductions for another, indicating that metric performance is not stable across cases. Importantly, these differences are visible even when the same metric is used throughout, suggesting that the observed variability is not only a consequence of metric choice but also reflects patient- and anatomy-specific differences in synthetic image fidelity. Because colour scales are normalised per patient, comparisons should focus on within-patient differences across models rather than absolute colour intensity across patients.

\FloatBarrier

\section{Conclusion}
Generative AI continues to advance rapidly for medical image synthesis, including cross-modal CT-to-MRI translation. However, our findings show that apparent image quality at the cohort level does not necessarily imply reliable performance for individual patients or clinically relevant anatomical regions. Across both quantitative metrics and blinded clinical assessment, model performance varied substantially by patient, image region, metric family, and reader interpretation. This reinforces the central limitation of average-based evaluation: global summaries can obscure patient-specific failures that may be clinically important. In this pilot study, we therefore argue that evaluation of synthetic MRI should move beyond aggregate image-level metrics. Patient-wise analysis revealed that no model was consistently favoured across all cases, while patch-wise assessment showed that quantitative similarity can vary spatially within the same image. The proposed patch-wise framework provides one practical route for examining localised metric behaviour, identifying regions of reduced agreement, and improving transparency around what different quantitative metrics actually measure. This is particularly important in suspected CES, where degradation near the vertebral canal or pathology is more consequential than mismatch in peripheral anatomy. At the same time, quantitative analysis should not be treated as a substitute for clinical judgement. Blinded expert evaluation remains essential for assessing whether synthetic images support meaningful anatomical and pathological interpretation, particularly when evaluating off-the-shelf generative models in clinically sensitive settings. In this work, we position patch-wise metrics not as a replacement for reader studies, but as a complementary tool for making quantitative evaluation more clinically aware and spatially transparent.
This study has two key limitations. First, the test cohort is small, which limits the generalisability of the observed patient-wise and region-wise trends. Second, the clinical survey used Likert-style ratings, which provide a controlled assessment but do not fully reflect routine radiologist workflow, where images are interpreted in clinical context and findings are communicated through structured or free-text impressions rather than isolated numerical scores. In addition, the patch-wise analysis used a coarse $4 \times 4$ decomposition, which provides an interpretable first step but does not capture finer anatomical structures or pathology-specific regions.
Future work will therefore expand this analysis to include more data, anatomy-aware regions of interest, and pathology-centred evaluation strategies. Clinical evaluation should also move towards more naturalistic simulated workflows, where radiologists review synthetic cases and record diagnostic impressions, perceived limitations, and management-relevant findings in a free-form or structured report-style format. Together, these extensions may help bridge the gap between technical image similarity and clinically meaningful reliability, supporting safer and more transparent development of generative models for emergency imaging.

\begin{credits}

\subsubsection{\ackname}  This publication has emanated from research conducted with the financial support of Taighde Éireann – Research Ireland, under Grant number [23/RC/13506] at the Research Ireland Centre - Rinn Artificial Intelligence. Additionally, this project received grants from the Mater Hospital Foundation and the UCD AI Healthcare Hub. 
\subsubsection{\discintname}
No competing interests to declare.
\end{credits}
%
%
%
\bibliographystyle{splncs04}
\bibliography{bib}
\end{document}